\documentclass[10pt,letterpaper,twocolumn]{article}
\usepackage[T1]{fontenc}
\usepackage{newtxtext}
\usepackage{helvet,courier}
\usepackage[margin=0.76in,top=0.78in,bottom=0.84in,columnsep=0.35in]{geometry}
\usepackage{graphicx,adjustbox}
\usepackage{amsmath,amsfonts,dsfont}
\pdfmapfile{+dstroke.map}
\usepackage{booktabs,hhline}
\usepackage[font=small,labelfont=bf]{caption}
\usepackage{placeins,float}
\usepackage[round,authoryear]{natbib}
\setcitestyle{aysep={},citesep={;}}
\usepackage{xcolor}
\definecolor{linkblue}{HTML}{185682}
\usepackage[colorlinks=true,allcolors=linkblue]{hyperref}
\hypersetup{
  pdftitle={HiMat: Hierarchical Informativeness for Materials Discovery Under Distribution Shift},
  pdfauthor={Xiean Wang and Pin Chen}
}
\title{\bfseries HiMat: Hierarchical Informativeness\\
       for Materials Discovery Under Distribution Shift}
\author{Xiean Wang \qquad Pin Chen\\[4pt]
  \small School of Computer Science and Engineering, Sun Yat-sen University\\
  \small National Supercomputer Center in Guangzhou\\
  \small wangxan@mail2.sysu.edu.cn, chenp85@mail.sysu.edu.cn}
\date{}

\begin{document}
\maketitle

\begin{abstract}

Discovering new materials requires identifying candidates that expand the known material space beyond existing observations. In this work, we propose HiMat, a model-agnostic informativeness scoring method that quantifies hierarchical material novelty through composition, prototype, and geometry signals computed directly from unlabeled structures. We evaluate HiMat through multi-round discovery simulations on four materials datasets under explicit distribution shift, including two realistic discovery scenarios. First, we treat a materials database as a temporal sequence and evaluate how effectively informativeness signals extend exploration from historical materials to newly emerging materials. Second, we investigate high-temperature superconductor discovery, where the initial labeled set contains only low-$\mathrm{T}_c$ materials and the goal is to identify candidates with much higher $\mathrm{T}_c$ values. Across datasets and baselines, HiMat achieves the lowest test error at every round. On \texttt{mp-20}, it maintains the smallest temporal generalization gap across all rounds, reducing the gap to roughly half that of the strongest baseline in several rounds. On \texttt{supercon3d}, it recovers 89.4\% of held-out high-temperature superconductors after a single round, compared with 15\% to 51\% for baseline methods. These results demonstrate that hierarchical novelty provides more effective guidance for discovering materials beyond the current labeled distribution than acquisition strategies based on limited novelty criteria.

\end{abstract}

\section{Introduction}

Discovering new materials with desirable properties is a fundamental challenge in materials science~\citep{chen2024learning,wang2026fusion,wang2025cspgym}. The rapid development of computational materials databases has expanded the accessible search space to millions of candidate crystal structures~\citep{merchant2023scaling}, offering unprecedented opportunities for data-driven materials discovery. However, exhaustively evaluating this vast space remains impractical because reliable property labels require expensive simulations or experimental measurements~\citep{lookman2019active,zhang2025unveiling}. This limitation shifts the central challenge of materials discovery from merely predicting properties to strategically deciding which candidates should be evaluated under limited resources. An effective discovery strategy should therefore prioritize materials that are most likely to expand current understanding of the materials space~\citep{raccuglia2016machine}, rather than repeatedly exploring regions that are already well characterized.

Material informativeness is closely related to how a candidate extends beyond existing knowledge. However, novelty in materials is not a single-dimensional concept~\citep{xie2018crystal}. A material can introduce new information through different aspects of its structure, including elemental composition~\citep{ward2016general}, crystallographic arrangement~\citep{togo2024spglib}, or local atomic environments~\citep{bartok2013representing}. These different forms of novelty capture distinct characteristics of the materials space and do not necessarily coincide with one another. For example, a compound containing familiar elements may still exhibit an unexplored structural motif, while a new composition may share local environments with previously studied materials~\citep{martirossyan2026all}. Therefore, assessing the potential value of unexplored materials requires a comprehensive characterization of novelty across multiple complementary perspectives.

In this work, we introduce HiMat, a hierarchical informativeness framework for materials discovery under distribution shift. HiMat characterizes candidate informativeness from multiple levels of material novelty and enables discovery beyond the current labeled distribution without relying on backbone model predictions. To evaluate discovery under realistic conditions, we establish a multi-round simulation protocol that explicitly incorporates distribution shift into materials discovery. We evaluate HiMat on four materials datasets, including structural complexity generalization from simple to complex crystal structures, compositional generalization across distinct chemical systems, temporal adaptation from historical materials to future database entries, and targeted discovery of high-temperature superconductors.

Our main contributions are as follows:
\begin{itemize}
    \item We propose HiMat. To the best of our knowledge, this is the first model-agnostic informativeness scoring method that decomposes candidate informativeness into composition, prototype, and geometry signals.
    \item A multi-round discovery framework is established to explicitly incorporate distribution shift into materials discovery, and the data splits and evaluation benchmark are released to support reproducible comparisons.
    \item We show that informativeness-guided sample selection can tackle two real-world challenges, namely how quickly a model trained on old data can catch up to the full diversity of materials discovered later, and how to find high-temperature superconductors when starting with nothing but low-$\mathrm{T}_c$ examples.
\end{itemize}

\begin{figure*}[t]
    \centering
    \includegraphics[width=0.88\textwidth]{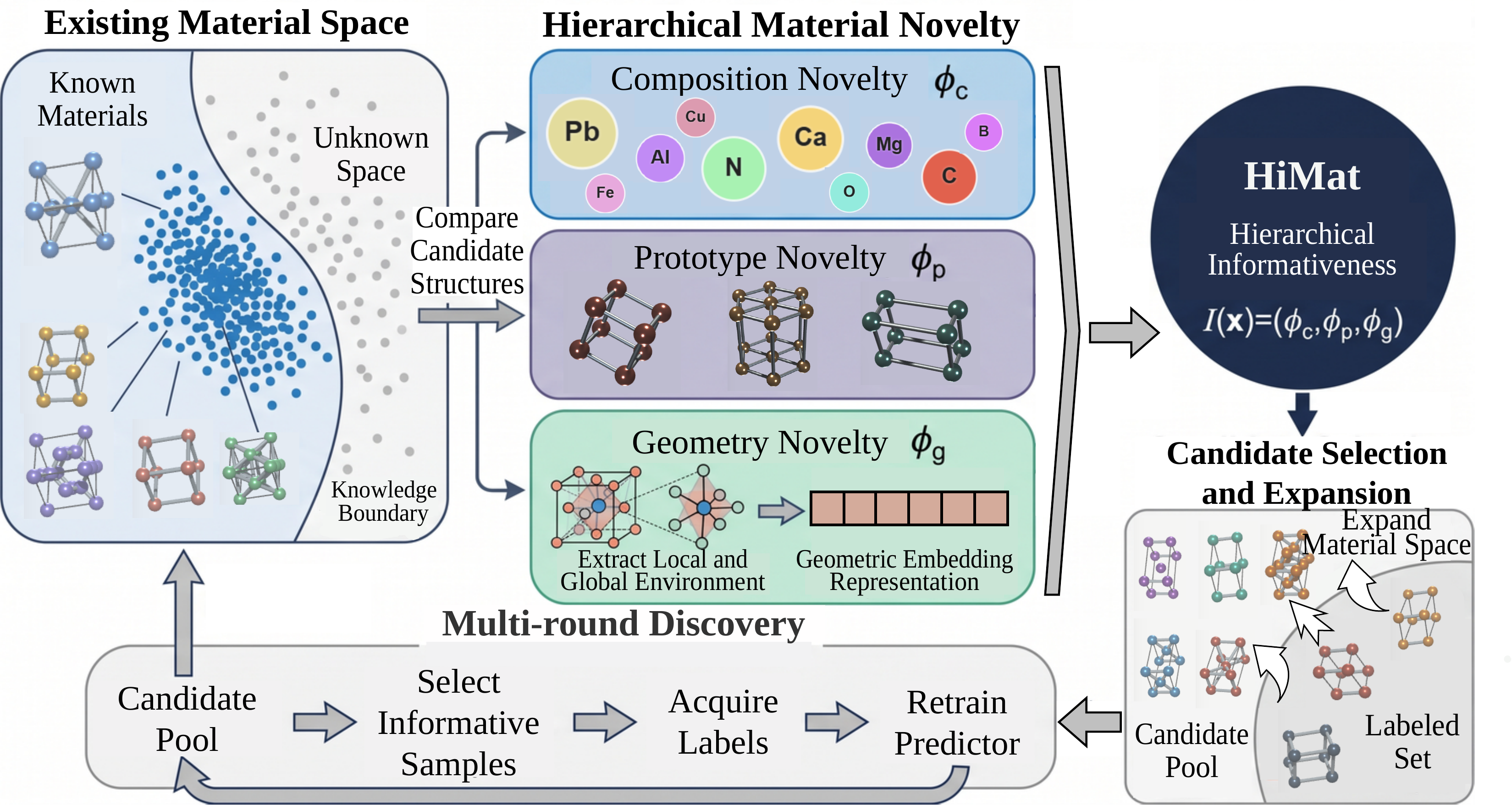}
    \caption{
    Overview of the HiMat framework.
    Candidate structures beyond the current knowledge boundary are compared against known materials to characterize three complementary forms of novelty.
    The three signals are combined into a single hierarchical informativeness score that guides candidate selection within the multi-round discovery loop, where informative candidates are selected, their labels are acquired, and the predictor is retrained on the expanded labeled set.
    }
    \label{fig:framework}
\end{figure*}

\section{Related Work}

\subsection{Datasets and Models}

Large-scale materials databases have enabled the development of data-driven materials research by providing diverse crystal structures and calculated properties. The Materials Project~\citep{jain2013commentary} contains hundreds of thousands of inorganic materials with first-principles properties and serves as one of the most widely used resources for crystal property prediction. The Open Quantum Materials Database~\citep{kirklin2015open} focuses on thermodynamic properties and phase stability, while JARVIS~\citep{choudhary2020joint} integrates electronic, mechanical, optical, and quantum properties from computational and experimental sources. AFLOW~\citep{curtarolo2012aflow} provides standardized high-throughput calculations, and NOMAD~\citep{draxl2019nomad} preserves large-scale simulation data for reproducible research. In addition, Matbench~\citep{dunn2020benchmarking} establishes standardized tasks and evaluation protocols for comparing materials machine learning models. Yet within these expanded databases, most candidate structures still lack labels for the property of interest, making informativeness measures essential for identifying which candidates are most valuable to label next.

With the growth of materials datasets, researchers have developed diverse neural architectures for structure-property prediction.
Early graph neural networks for crystals progressed from atomic graph
convolutions~\citep{xie2018crystal} and continuous-filter
convolutions~\citep{schutt2018schnet} to architectures incorporating
global attributes~\citep{chen2019graph} and angular
relationships~\citep{choudhary2021atomistic}. More recent transformer-based
approaches~\citep{yan2022periodic,yan2024complete,chen2024learning,ito2025crystalframer}
further improved prediction performance through attention mechanisms and
property-specialized architectures.
Despite these advances, different models rely on distinct structural assumptions and are suitable for different prediction scenarios. Some models emphasize local atomic environments, while others focus on global structural relationships~\citep{zhang2026equiewald} or property-specific patterns. Therefore, no single architecture can fully capture the diversity of material structures and discovery objectives across different material spaces.

\subsection{Hierarchical Informativeness}

The informativeness of a material is closely related to the characteristics of its composition, crystal structure, and local atomic environments. Composition-based representations provide a direct description of chemical diversity by encoding elemental properties and stoichiometric information. \citet{ward2016general} introduced a composition feature engineering framework that summarizes chemical characteristics, including atomic properties and elemental statistics. Such descriptors have been widely used for measuring chemical differences and predicting material properties. However, composition alone cannot distinguish materials with identical elements but different structural organizations.

Crystal prototypes provide a higher-level description of structural arrangement by capturing how atoms are organized within a lattice. Symmetry analysis tools such as spglib~\citep{togo2024spglib} and structure comparison methods in pymatgen~\citep{ong2013python} enable identification of crystallographic relationships through space groups and atomic site information. These approaches support prototype classification and polymorph analysis, but they mainly focus on structural equivalence rather than quantifying whether a prototype represents unexplored regions of material space.

Local geometric environments provide a finer description of atomic arrangements and have been extensively studied in materials representation.~\citet{behler2007generalized} introduced symmetry functions to construct invariant atomic environment representations.~\citet{bartok2013representing} proposed the Smooth Overlap of Atomic Positions~(SOAP) descriptor, which captures local structural differences while preserving rotational and translational invariance. More recent approaches have further improved atomic environment representations through many-body descriptors and learned structural embeddings~\citep{huo2022unified,cui2024geometry}. These representations provide powerful tools for characterizing geometric differences between materials.

Although composition, prototype, and geometry representations have each been extensively investigated, existing studies usually analyze material characteristics from individual perspectives. A material can exhibit novelty in chemical composition, crystallographic organization, or local geometry, and these different forms of novelty may not coincide. Therefore, evaluating material informativeness for discovery requires a unified framework that considers multiple hierarchical structural characteristics.

\subsection{Active Learning for Materials}

Active learning has been explored as an effective strategy for reducing the cost of materials characterization by selecting informative candidates from large unlabeled pools. A common strategy is uncertainty-based selection~\citep{lookman2019active}, where candidates with high predictive uncertainty are prioritized for additional measurements. Bayesian active learning estimates uncertainty from posterior distributions, while deep learning approaches approximate uncertainty through model ensembles or stochastic inference~\citep{tan2026matuq}. Deep Ensemble~\citep{lakshminarayanan2017simple} estimates epistemic uncertainty from prediction variance across independently trained models, and MC Dropout~\citep{gal2016dropout} interprets stochastic dropout inference as approximate Bayesian estimation. Evidential regression~\citep{amini2020deep,xu2026evidential} further learns uncertainty-aware predictive distributions, while conformal prediction~\citep{shafer2008tutorial} provides calibrated uncertainty intervals with statistical guarantees.

Several studies have investigated the combination of uncertainty and diversity for materials discovery. FUSION~\citep{wang2026fusion} integrates predictive uncertainty with diversity-based selection to balance exploitation of model knowledge and exploration of unexplored candidates during materials screening. This approach demonstrates that combining complementary acquisition signals can improve discovery efficiency compared with uncertainty-based selection alone. However, its diversity criterion relies on a predefined representation space and does not explicitly distinguish different levels of material novelty.

Despite these advances, existing active learning strategies define informativeness primarily through model uncertainty or diversity in a fixed representation space. Uncertainty reflects the model's confidence given the current labeled set and does not directly indicate whether a candidate introduces new chemical or structural information. Diversity is typically measured as a single geometric distance, which conflates distinct forms of novelty and cannot indicate whether the difference arises from composition, prototype, or local geometry. Effective discovery beyond the labeled distribution therefore requires disentangling novelty across these structural levels rather than collapsing it into a single uncertainty or diversity score.

\section{Methodology}

\subsection{Problem Formulation}

We formulate materials discovery as a multi-round simulation for evaluating backbone models with informativeness scoring methods. Let $\mathcal{D}$ be divided into an initial labeled set $\mathcal{D}_{\mathrm{L}}^{(0)}$ with $N_0$ crystals, a candidate pool $\mathcal{P}^{(0)}$ with $N_{\mathrm{P}}$ crystals and hidden labels, and a fixed test set $\mathcal{D}_{\mathrm{T}}$.

The simulation contains $R$ rounds. At round $r \in \{1,\ldots,R\}$, based on the informativeness scores $\mathcal{I}^{(r)}$, a batch of $B_r$ crystals with the largest scores is selected from $\mathcal{P}^{(r-1)}$,
\begin{equation}
    \mathcal{B}^{(r)}
    =
    \operatorname*{arg\,top}_{\mathcal{B} \subseteq \mathcal{P}^{(r-1)},\, |\mathcal{B}| = B_r}
    \sum_{\mathbf{x} \in \mathcal{B}} \mathcal{I}^{(r)}(\mathbf{x}).
    \label{eq:batch_selection}
\end{equation}
After observing the labels of $\mathcal{B}^{(r)}$, we update the labeled set and candidate pool as
\begin{align}
    \mathcal{D}_{\mathrm{L}}^{(r)}
    &= \mathcal{D}_{\mathrm{L}}^{(r-1)} \cup \mathcal{B}^{(r)},
    \label{eq:labeled_set_update} \\
    \mathcal{P}^{(r)}
    &= \mathcal{P}^{(r-1)} \setminus \mathcal{B}^{(r)}.
    \label{eq:pool_update}
\end{align}
The model $f_{\theta}^{(r)}$ is trained on $\mathcal{D}_{\mathrm{L}}^{(r)}$. The initial model $f_{\theta}^{(0)}$ is trained on $\mathcal{D}_{\mathrm{L}}^{(0)}$. We evaluate prediction accuracy on $\mathcal{D}_{\mathrm{T}}$ by mean absolute error,
\begin{equation}
    \mathrm{MAE}^{(r)}
    =
    \frac{1}{|\mathcal{D}_{\mathrm{T}}|}
    \sum_{(\mathbf{x}_i,\, y_i) \in \mathcal{D}_{\mathrm{T}}}
    \bigl| f_{\theta}^{(r)}(\mathbf{x}_i) - y_i \bigr|.
    \label{eq:mae}
\end{equation}
The cumulative number of labeled crystals after round $r$ is $N_{\mathrm{L}}^{(r)} = N_0 + \sum_{j=1}^{r} B_j$. We report $\mathrm{MAE}^{(r)}$ as a function of $N_{\mathrm{L}}^{(r)}$ over the $R$ rounds of the simulation.

\subsection{HiMat}

HiMat assigns each candidate crystal an informativeness score $\mathcal{I}^{(r)}(\mathbf{x})$ from three components. These components measure composition novelty, prototype novelty, and geometry novelty. \autoref{fig:framework} summarizes this framework.

The composition component measures the novelty of the elemental composition of $\mathbf{x}$ relative to $\mathcal{D}_{\mathrm{L}}^{(r-1)}$. We represent each crystal composition by the atom-fraction-weighted average of electronegativity, atomic radius, and first ionization energy, which gives $\mathbf{c}(\mathbf{x}) \in \mathbb{R}^3$. We apply per-attribute z-score normalization using statistics computed from $\mathcal{D}_{\mathrm{L}}^{(0)} \cup \mathcal{P}^{(0)}$, and obtain $\tilde{\mathbf{c}}(\mathbf{x})$. This step uses only unlabeled compositional information; candidate structures are available, but their target properties remain hidden. The composition informativeness is
\begin{equation}
\begin{adjustbox}{max width=0.90\linewidth}
$
\displaystyle
    \phi_c^{(r)}(\mathbf{x})
    =
    1 - \frac{1}{|\mathcal{D}_{\mathrm{L}}^{(r-1)}|}
    \sum_{t \in \mathcal{D}_{\mathrm{L}}^{(r-1)}}
    \exp\!\left(
        -\frac{\|\tilde{\mathbf{c}}(\mathbf{x}) - \tilde{\mathbf{c}}(t)\|^2}
        {2\sigma_c^2}
    \right),
    \label{eq:phi_c}
$
\end{adjustbox}
\end{equation}
where $\sigma_c = \bar{d} / \sqrt{2 \ln 2}$ and $\bar{d}$ is the median pairwise $L^2$ distance between normalized composition vectors in $\mathcal{D}_{\mathrm{L}}^{(0)} \cup \mathcal{P}^{(0)}$. With this bandwidth, a labeled neighbor at the median distance $\bar{d}$ contributes a kernel value of $0.5$; consequently, $\phi_c^{(r)}(\mathbf{x})$ reflects the local density of labeled compositions around $\mathbf{x}$ and is large when $\mathbf{x}$ lies in a sparsely labeled region of composition space and small when $\mathbf{x}$ lies in a densely labeled region.

The prototype component measures the novelty of the topological arrangement of atomic sites. We define the prototype key of crystal $\mathbf{x}$ as
\begin{equation}
    p(\mathbf{x})
    =
    \bigl(n_{\mathrm{sg}}(\mathbf{x}), \mathbf{w}(\mathbf{x})\bigr),
    \label{eq:proto_key}
\end{equation}
where $n_{\mathrm{sg}}(\mathbf{x})$ is the international space group number computed by \texttt{spglib}~\citep{togo2024spglib}, and $\mathbf{w}(\mathbf{x})$ is the Wyckoff letter count vector of all occupied sites.

Let $\rho(p, \mathcal{D}_{\mathrm{L}}^{(r-1)})$ be the fraction of labeled crystals whose prototype key is $p$. We smooth the prototype density with a similarity function that requires space group agreement and then computes multiset Jaccard similarity between Wyckoff letter count vectors. For prototype keys $p(\mathbf{x})$ and $p(\mathbf{x}')$, we define
\begin{equation}
\begin{adjustbox}{max width=0.90\linewidth}
$
\displaystyle
    \mathrm{sim}_{\mathrm{proto}}\!\left(p(\mathbf{x}), p(\mathbf{x}')\right)
    =
    \mathds{1}\!\left[n_{\mathrm{sg}}(\mathbf{x}) = n_{\mathrm{sg}}(\mathbf{x}')\right]
    \cdot
    \frac{\displaystyle\sum_{\ell}
    \min\!\bigl(\mathbf{w}(\mathbf{x})_\ell, \mathbf{w}(\mathbf{x}')_\ell\bigr)}
    {\displaystyle\sum_{\ell}
    \max\!\bigl(\mathbf{w}(\mathbf{x})_\ell, \mathbf{w}(\mathbf{x}')_\ell\bigr)}.
    \label{eq:sim_proto}
$
\end{adjustbox}
\end{equation}
The sums include all Wyckoff letters $\ell$ that appear in either count vector. The Jaccard ratio is defined as $1$ when both count vectors are empty. Prototype keys from different space groups have $\mathrm{sim}_{\mathrm{proto}}(p(\mathbf{x}), p(\mathbf{x}')) = 0$. The prototype density of $\mathbf{x}$ is
\begin{equation}
    \tilde{\rho}^{(r)}(\mathbf{x})
    =
    \sum_{p'}
    \rho\!\left(p', \mathcal{D}_{\mathrm{L}}^{(r-1)}\right)
    \cdot
    \mathrm{sim}_{\mathrm{proto}}\!\left(p(\mathbf{x}), p'\right),
    \label{eq:proto_density}
\end{equation}
where the sum is over all distinct prototype keys in $\mathcal{D}_{\mathrm{L}}^{(r-1)}$. The prototype informativeness is
\begin{equation}
    \phi_p^{(r)}(\mathbf{x})
    =
    \exp\!\left(-\sigma_p \cdot \tilde{\rho}^{(r)}(\mathbf{x})\right),
    \label{eq:phi_p}
\end{equation}
where $\sigma_p = \ln 2 / \bar{\rho}$. To compute $\bar{\rho}$, we evaluate the prototype density via Equation~\eqref{eq:proto_density} with $r = 1$ for every crystal $\mathbf{x} \in \mathcal{D}_{\mathrm{L}}^{(0)} \cup \mathcal{P}^{(0)}$. We then set $\bar{\rho}$ to the median of $\tilde{\rho}^{(1)}(\mathbf{x})$ over $\mathcal{D}_{\mathrm{L}}^{(0)} \cup \mathcal{P}^{(0)}$. With this choice, a candidate whose prototype density equals $\bar{\rho}$ receives $\phi_p^{(r)}(\mathbf{x}) = 1/2$. If $p(\mathbf{x})$ has zero prototype similarity to every prototype key represented in $\mathcal{D}_{\mathrm{L}}^{(r-1)}$, then $\tilde{\rho}^{(r)}(\mathbf{x}) = 0$ and $\phi_p^{(r)}(\mathbf{x}) = 1$.

The geometry component measures the local density of the labeled set around $\mathbf{x}$ in local atomic environment space. We represent each crystal by a fixed-length geometric fingerprint $\boldsymbol{\Phi}(\mathbf{x})$ derived from SOAP descriptors~\citep{bartok2013representing} and normalized to unit $L^2$ norm, so that structurally similar local environments yield nearby representations under this embedding. We estimate geometric affinity as
\begin{equation}
    \hat{f}^{(r)}(\mathbf{x})
    =
    \frac{1}{|\mathcal{D}_{\mathrm{L}}^{(r-1)}|}
    \sum_{t \in \mathcal{D}_{\mathrm{L}}^{(r-1)}}
    \boldsymbol{\Phi}(\mathbf{x})^\top \boldsymbol{\Phi}(t).
    \label{eq:geo_affinity}
\end{equation}
The geometry informativeness is
\begin{equation}
    \phi_g^{(r)}(\mathbf{x})
    =
    \exp\!\left(
        -\frac{\hat{f}^{(r)}(\mathbf{x})}{\sigma_g}
    \right),
    \label{eq:phi_g}
\end{equation}
where $\sigma_g = \bar{f} / \ln 2$. To compute $\bar{f}$, we evaluate the geometric affinity $\hat{f}^{(1)}(\mathbf{x})$ via Equation~\eqref{eq:geo_affinity} for every crystal $\mathbf{x} \in \mathcal{D}_{\mathrm{L}}^{(0)} \cup \mathcal{P}^{(0)}$, using $\mathcal{D}_{\mathrm{L}}^{(0)}$ as the labeled reference set. We then set $\bar{f}$ to the median of these values. With this choice, a candidate whose geometric affinity equals $\bar{f}$ receives $\phi_g^{(r)}(\mathbf{x}) = 1/2$.

The constants $\sigma_c$, $\sigma_p$, and $\sigma_g$, together with the reference statistics $\bar{d}$, $\bar{\rho}$, and $\bar{f}$, are computed once from $\mathcal{D}_{\mathrm{L}}^{(0)} \cup \mathcal{P}^{(0)}$ before the first round and remain fixed throughout the simulation. Each constant places the decision boundary of its component at the median of the corresponding distribution, so a candidate at the median distance, density, or affinity receives an informativeness value of one half from that component.

HiMat combines the three components by a weighted geometric mean. Let $\mathcal{K} = \{c, p, g\}$ index the composition, prototype, and geometry components, and let $\mathbf{w} = (w_c, w_p, w_g)$ denote the corresponding weights, which lie on the probability simplex with $\sum_{k \in \mathcal{K}} w_k = 1$ and $w_k \geq 0$ for all $k \in \mathcal{K}$. The informativeness score is
\begin{equation}
    \mathcal{I}^{(r)}(\mathbf{x})
    =
    \prod_{k \in \mathcal{K}}
    \left(\phi_k^{(r)}(\mathbf{x})\right)^{w_k}.
    \label{eq:himat}
\end{equation}
We recompute $\phi_c^{(r)}(\mathbf{x})$, $\phi_p^{(r)}(\mathbf{x})$, and $\phi_g^{(r)}(\mathbf{x})$ from $\mathcal{D}_{\mathrm{L}}^{(r-1)}$ at the start of each round.

\section{Experiments}

\begin{figure*}[t]
    \centering
    \includegraphics[width=\textwidth]{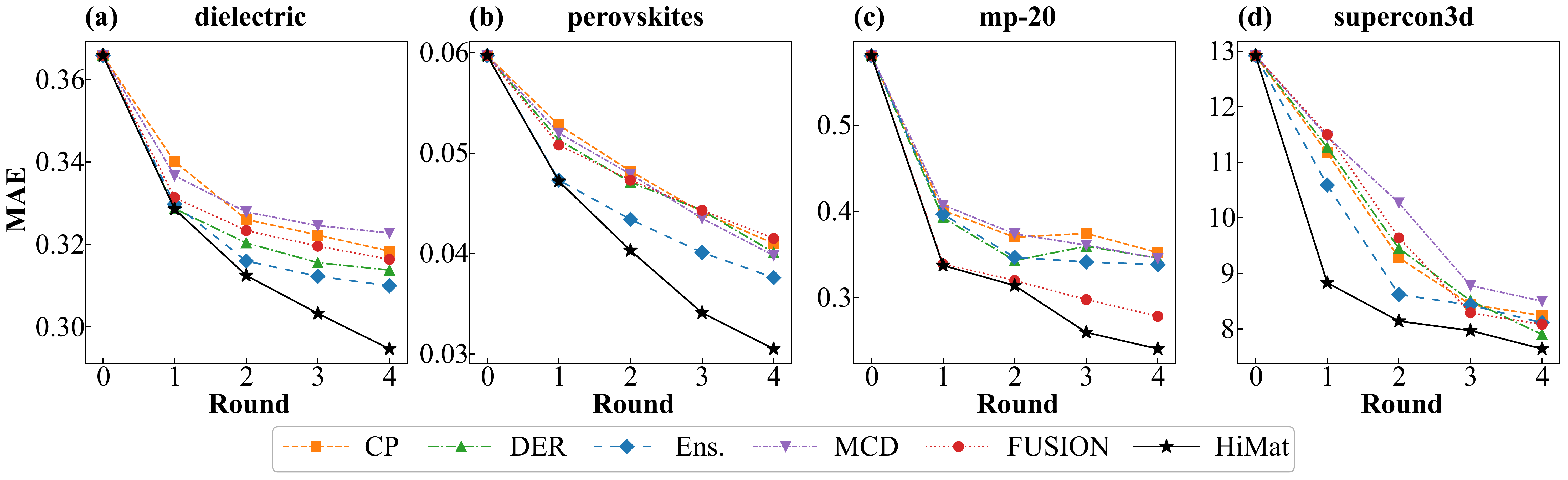}
    \caption{
    Test MAE across the initial round and four active learning rounds on four datasets.
    Lower MAE indicates better predictive accuracy on the out-of-distribution test set. Each curve shows the mean test MAE across five folds.
    }
    \label{fig:main_results}
\end{figure*}

\subsection{Experimental Setup}

\paragraph{Datasets.}
We evaluate HiMat on four datasets spanning two evaluation regimes. For benchmark evaluation, we use \texttt{matbench\_dielectric}~\citep{dunn2020benchmarking}, which contains 4{,}764 inorganic crystals with refractive index targets, and \texttt{matbench\_perovskites}~\citep{dunn2020benchmarking}, which contains 18{,}928 perovskite structures with formation energy targets. For realistic discovery evaluation, we use \texttt{mp-20}~\citep{jain2013commentary}, a curated subset of the Materials Project containing 45{,}229 crystals with band gap targets, and 1{,}016 ordered structures from \texttt{supercon3d}~\citep{chen2024learning} with critical temperature $\mathrm{T}_c$ targets.

\paragraph{Distribution shift construction.}
All four datasets are evaluated under explicit out-of-distribution splits that reflect realistic deployment scenarios. Each dataset is partitioned into a fixed initial labeled set $\mathcal{D}_{\mathrm{L}}^{(0)}$ comprising $20\%$ of structures, a held-out test set $\mathcal{D}_{\mathrm{T}}$ comprising $20\%$ of structures, and a candidate pool $\mathcal{P}^{(0)}$ comprising the remaining $60\%$ of structures. The datasets differ in the criterion used to construct this partition. For \texttt{matbench\_dielectric}, structures are ordered by atom count ascending, and the bottom $20\%$ form $\mathcal{D}_{\mathrm{L}}^{(0)}$, while the remaining $80\%$ constitute the out-of-distribution zone and are randomly divided into $\mathcal{D}_{\mathrm{T}}$ and $\mathcal{P}^{(0)}$. For \texttt{matbench\_perovskites}, structures are grouped by element set, and groups are assigned to the three subsets so that all structures sharing an element set belong to the same subset. For \texttt{mp-20}, structures are ordered by their Materials Project identifier, which encodes database entry time, and the earliest $20\%$ form $\mathcal{D}_{\mathrm{L}}^{(0)}$, while the remaining $80\%$ are randomly divided into $\mathcal{D}_{\mathrm{T}}$ and $\mathcal{P}^{(0)}$. For \texttt{supercon3d}, structures are ordered by $\mathrm{T}_c$ value ascending, and the lowest $20\%$ form $\mathcal{D}_{\mathrm{L}}^{(0)}$, placing high-$\mathrm{T}_c$ superconductors in the out-of-distribution zone to directly target the discovery of high-temperature superconductivity. For \texttt{matbench\_dielectric}, \texttt{mp-20}, and \texttt{supercon3d}, $\mathcal{D}_{\mathrm{L}}^{(0)}$ remains identical across all folds, while the division of the out-of-distribution zone into $\mathcal{D}_{\mathrm{T}}$ and $\mathcal{P}^{(0)}$ varies per fold using the fold index as the random seed. For \texttt{matbench\_perovskites}, the group assignment itself varies per fold. We generate $5$ folds for each dataset and report the mean of $\mathrm{MAE}^{(r)}$ across folds. We run $R = 4$ active learning rounds after an initial round $0$. The active learning batch size is fixed per dataset as $B_r = \lfloor |\mathcal{P}^{(0)}|/R \rfloor$ for rounds $r=1,\ldots,R-1$, with the final round absorbing any remaining candidates so that the pool is fully exhausted by~round~$R$.

\paragraph{Backbone models.}
We pair each dataset with a backbone model that achieves strong predictive performance on that task. For \texttt{matbench\_dielectric} and \texttt{matbench\_perovskites}, we use ALIGNN~\citep{choudhary2021atomistic}, which encodes both interatomic bond lengths and bond angles through line-graph convolutions. For \texttt{mp-20}, we use CrystalFramer~\citep{ito2025crystalframer}, a transformer architecture that achieves state-of-the-art band gap prediction on this benchmark. For \texttt{supercon3d}, we use SODNet~\citep{chen2024learning}, which is designed for superconductivity prediction from crystal structure. All backbone models are trained at each round $r$ on the current labeled set $\mathcal{D}_{\mathrm{L}}^{(r)}$ by fine-tuning the checkpoint from the previous round. A random 20\% of $\mathcal{D}_{\mathrm{L}}^{(r)}$ is held out for early stopping; the normalizer for regression targets is refitted on the remaining training samples at each round.

\paragraph{Baselines.}
We compare HiMat against the following informativeness scoring strategies. \textit{Deep Evidential Regression} (DER)~\citep{amini2020deep, soleimany2021evidential} scores each candidate by the epistemic uncertainty of a deep evidential regression head, computed as $\beta / (\nu(\alpha - 1))$ from the predicted evidential parameters. \textit{Deep Ensemble} (Ens.)~\citep{rahman2024enhancing} trains $5$ independent models and scores candidates by the variance of their denormalized predictions. \textit{MC Dropout} (MCD)~\citep{thaler2024active} performs $T = 30$ stochastic forward passes through the backbone with dropout layers activated at inference time and scores candidates by the variance across passes. \textit{Conformal Prediction} (CP)~\citep{hu2022robust,li2024conformalized} calibrates a normalized split conformal predictor on a held-out calibration set carved from the current labeled data, and scores candidates by the half-width of their normalized prediction interval, $\hat{q} \cdot \sigma(\mathbf{x})$, where $\hat{q}$ is the empirical quantile of nonconformity scores at level $1 - \alpha$ with $\alpha = 0.1$. \textit{FUSION}~\citep{wang2026fusion} combines predictive uncertainty from the backbone model with diversity in a fixed representation space, selecting candidates that balance high uncertainty and high dissimilarity to the current labeled set. All baselines use the same backbone model, training protocol, and random seeds as HiMat. HiMat uses equal weights $w_c = w_p = w_g = 1/3$.

\subsection{Main Results}

\autoref{fig:main_results} shows the test MAE trajectory for HiMat and all baselines on the four datasets. HiMat achieves the lowest MAE at round 4 on every dataset, and the margin over the strongest baseline generally widens as the number of rounds increases. On \texttt{matbench\_dielectric}, HiMat reaches an MAE of 0.295 at round 4, compared to 0.310 for Deep Ensemble, the closest baseline. On \texttt{matbench\_perovskites}, HiMat attains 0.0305, while the closest baseline, Deep Ensemble, reaches 0.0376, a relative reduction of over 18\%. The advantage of HiMat is also evident on the two realistic discovery datasets, \texttt{mp-20} and \texttt{supercon3d}, where the initial labeled set is drawn from a narrow region of the underlying distribution. On \texttt{supercon3d}, HiMat reduces the round 0 MAE of 12.92 to 7.635 by round 4, outperforming every baseline, which converge between 7.898 and 8.495. Notably, HiMat outperforms FUSION at every acquisition round on all four datasets despite FUSION's explicit diversity term, suggesting that hierarchical novelty signals can guide the selection of diverse candidates.

\subsection{Realistic Discovery Scenarios}

\paragraph{Temporal Distribution Shift on mp-20.}

Materials databases grow continuously, and materials entered at later dates often differ systematically from those entered earlier. A model trained under this shift may reduce its overall test error while still performing poorly on the most recently entered materials, since the labeled pool remains dominated by earlier entries. We therefore split the test set by database entry time into a near-term half and a far-term half, each containing 50\% of the test crystals, and define the temporal generalization gap $\Delta^{(r)}$ as the far-term MAE minus the near-term MAE at round $r$. A smaller magnitude of $\Delta^{(r)}$ indicates that the model predicts far-term materials with accuracy comparable to near-term materials.

\autoref{tab:temporal_gap_delta} reports $\Delta^{(r)}$ for HiMat and all baselines across four active learning rounds.

HiMat achieves the smallest gap at every round, with $\Delta^{(r)}$ reduced to roughly half the magnitude observed for the other methods in several rounds. This result suggests that the hierarchical informativeness signals in HiMat provide more effective guidance for exploring materials beyond the current labeled distribution, leading to more balanced generalization across near-term and far-term materials.

\begin{table}[H]
    \centering
    \setlength{\tabcolsep}{3pt}
    \begin{tabular}{l|cccc}
        \noalign{\hrule height 1.5pt}
        \textbf{Method} & \textbf{Round 1} & \textbf{Round 2} & \textbf{Round 3} & \textbf{Round 4} \\
        \hhline{-|-|-|-|-}
        DER            & $0.0671$ & $0.0546$ & $0.0627$ & $0.0556$ \\
        Ens.   & $0.0609$ & $0.0552$ & $0.0564$ & $0.0557$ \\
        MCD    & $0.0574$ & $0.0593$ & $0.0611$ & $0.0599$ \\
        CP     & $0.0611$ & $0.0585$ & $0.0570$ & $0.0584$ \\
        FUSION & $0.0594$ & $0.0540$ & $0.0554$ & $0.0476$ \\
        HiMat          & $\mathbf{0.0366}$ & $\mathbf{0.0375}$ & $\mathbf{0.0230}$ & $\mathbf{0.0425}$ \\
        \noalign{\hrule height 1.5pt}
    \end{tabular}
    \caption{
    Mean temporal generalization gap across five folds on \texttt{mp-20}. Smaller magnitude indicates
    more uniform generalization from near-term to far-term data.}
    \label{tab:temporal_gap_delta}
\end{table}

\paragraph{Targeted Property Discovery on supercon3d.}

Discovering high-temperature superconductors is a central goal of condensed matter physics, yet experimental synthesis remains costly and the materials of greatest interest occupy the far tail of the $\mathrm{T}_c$ distribution. We construct a scenario that directly tests this challenge. $\mathcal{D}_{\mathrm{L}}^{(0)}$ contains only low-$\mathrm{T}_c$ materials, and every high-$\mathrm{T}_c$ candidate is hidden in $\mathcal{P}^{(0)}$, forcing each method to extrapolate toward high-$\mathrm{T}_c$ regions from its low-$\mathrm{T}_c$ initial labeled set. We define a material as high-$\mathrm{T}_c$ if its critical temperature exceeds $\tau = 77\,\text{K}$, the boiling point of liquid nitrogen and the standard engineering criterion for practical superconductivity~\citep{bednorz1986possible}. We track the cumulative fraction of high-$\mathrm{T}_c$ materials recovered across rounds,
\begin{equation}
    \mathrm{Recovery}^{(r)} = \frac{\bigl|\bigl\{\mathbf{x} \in \bigcup_{r'=1}^{r} \mathcal{B}^{(r')} : \mathrm{T}_c(\mathbf{x}) > \tau \bigr\}\bigr|}{\bigl|\bigl\{\mathbf{x} \in \mathcal{P}^{(0)} : \mathrm{T}_c(\mathbf{x}) > \tau \bigr\}\bigr|}.
    \label{eq:recovery}
\end{equation}
Because all methods must exhaust the pool by round $R$, every method reaches $\mathrm{Recovery}^{(R)} = 1$; the meaningful difference lies in how quickly each method reaches high recovery in earlier rounds.

\begin{figure}[t]
    \centering
    \includegraphics[width=0.82\linewidth]{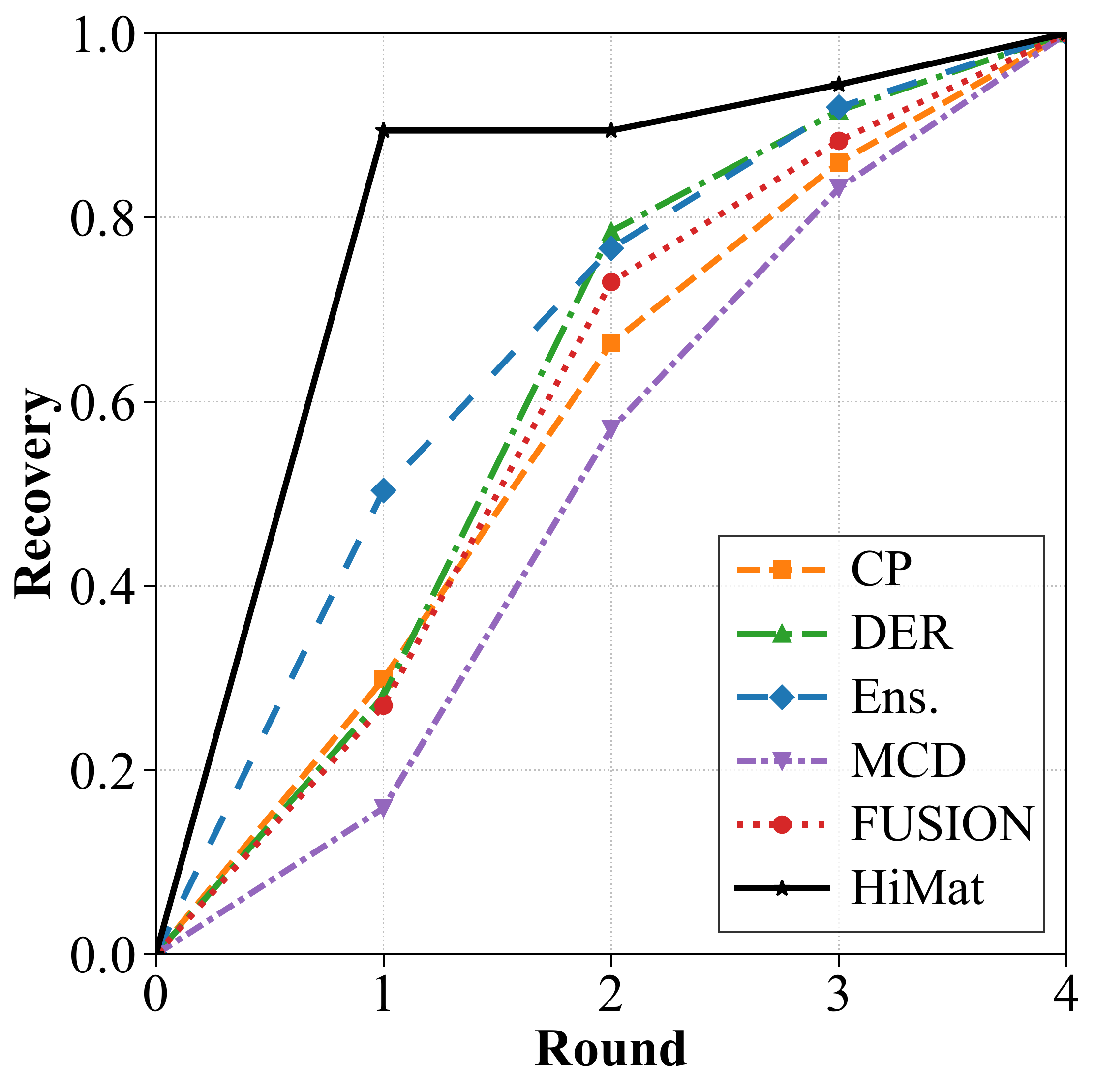}
    \caption{High-$\mathrm{T}_c$ $\mathrm{Recovery}^{(r)}$ on \texttt{supercon3d}, averaged across five folds.}
    \label{fig:recovery_curve}
\end{figure}

\begin{figure}[t]
    \centering
    \includegraphics[width=\linewidth]{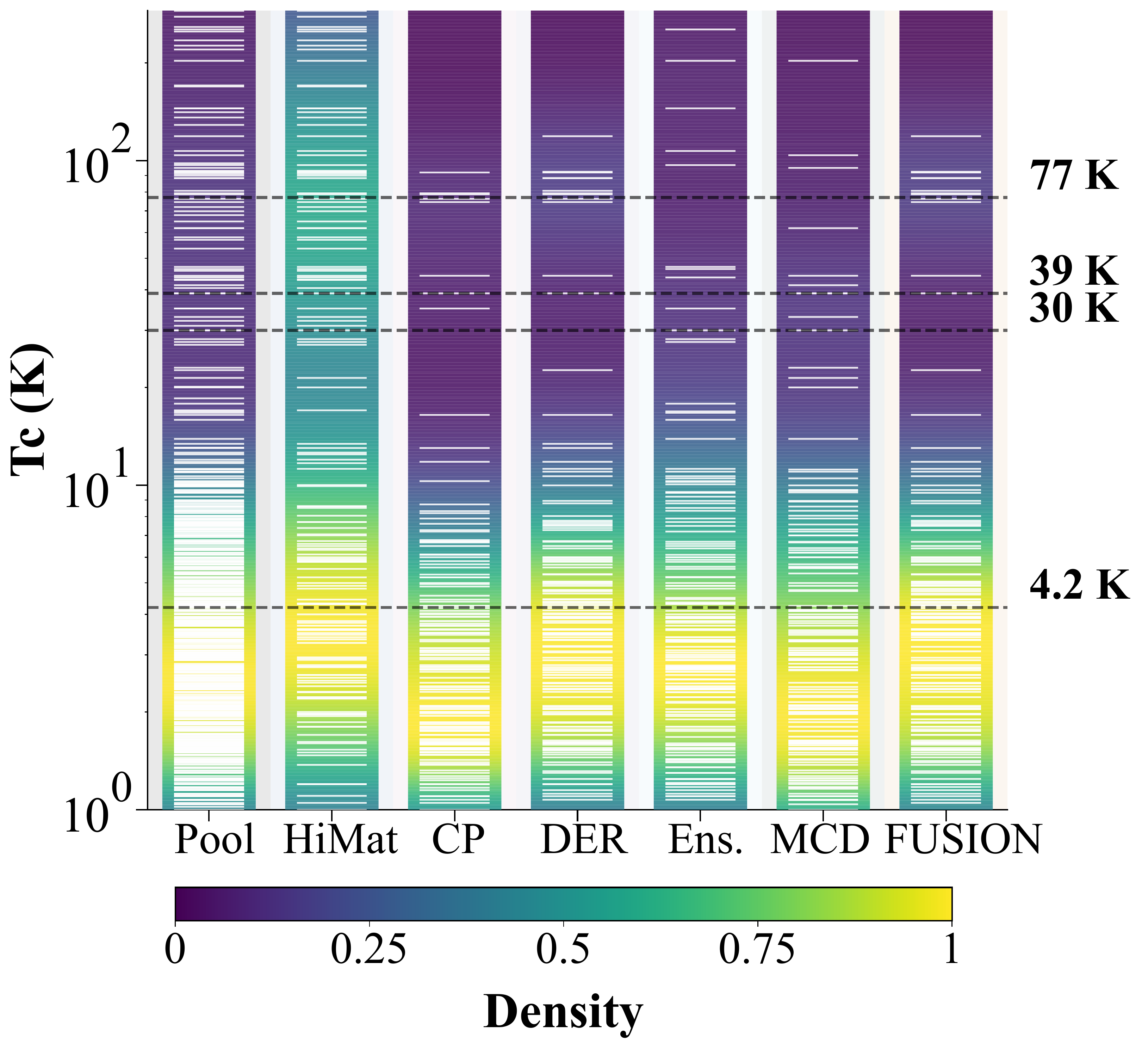}
    \caption{$\mathrm{T}_c$ distributions in a single fold for each method's round-1 batch $\mathcal{B}^{(1)}$ and the full pool $\mathcal{P}^{(0)}$. Each white tick marks the $\mathrm{T}_c$ of one selected sample.}
    \label{fig:tc_strip}
\end{figure}

\autoref{fig:recovery_curve} shows $\mathrm{Recovery}^{(r)}$ for each method. HiMat recovers $89.4\%$ of all high-$\mathrm{T}_c$ superconductors in $\mathcal{P}^{(0)}$ after a single round. The baselines recover between $15\%$ and $51\%$ at round~1. \autoref{fig:tc_strip} reveals the underlying mechanism by showing the $\mathrm{T}_c$ distribution of the round-1 batch $\mathcal{B}^{(1)}$ selected by each method, alongside the full pool $\mathcal{P}^{(0)}$ as a reference. Four dashed horizontal lines mark physically meaningful thresholds: $4.2\,\text{K}$ is the boiling point of liquid helium, below which conventional low-$\mathrm{T}_c$ superconductors operate; $30\,\text{K}$ is the conventional high-$\mathrm{T}_c$ boundary established by the discovery of cuprate superconductors~\citep{bednorz1986possible}; $39\,\text{K}$ is the highest confirmed $\mathrm{T}_c$ of any phonon-mediated superconductor at ambient pressure, achieved by MgB$_2$~\citep{nagamatsu2001superconductivity}; and $77\,\text{K}$ is the liquid nitrogen threshold $\tau$. The HiMat column exhibits a pronounced concentration of density above $77\,\text{K}$, closely tracking the high-$\mathrm{T}_c$ tail of the pool, whereas baselines select batches whose $\mathrm{T}_c$ distributions remain anchored near the low-$\mathrm{T}_c$ region. HiMat achieves this without any access to $\mathrm{T}_c$ labels during selection; its informativeness scores naturally prioritize chemically and geometrically distinct candidates, which in this dataset correlate strongly with high $\mathrm{T}_c$.

\subsection{Ablation Study}

We investigate the contribution and robustness of different components in HiMat through component combination and representation ablation studies. We first evaluate different combinations of the composition, prototype, and geometry signals in Equation~\eqref{eq:himat}. We evaluate seven component configurations on \texttt{matbench\_dielectric} with the ALIGNN backbone, including three single-component settings, three two-component combinations, and the full HiMat model with all three components. \autoref{tab:ablation} reports the test MAE after each round.

The full HiMat consistently outperforms all single-component and two-component configurations. The three single-component settings perform similarly, suggesting that no individual novelty signal dominates the others in isolation. Combining two components improves performance over the corresponding single-component settings in most cases, while integrating all three components provides further gains. 

\begin{table}[H]
    \centering
    \setlength{\tabcolsep}{3pt}
    \begin{tabular}{l|cccc}
        \noalign{\hrule height 1.5pt}
        \textbf{Config.} & $\mathbf{MAE^{(1)}}$ & $\mathbf{MAE^{(2)}}$ & $\mathbf{MAE^{(3)}}$ & $\mathbf{MAE^{(4)}}$ \\
        \hhline{-|-|-|-|-}
        Only $\phi_c$              & $0.345$ & $0.337$ & $0.327$ & $0.323$ \\
        Only $\phi_p$              & $0.349$ & $0.340$ & $0.332$ & $0.327$ \\
        Only $\phi_g$              & $0.340$ & $0.332$ & $0.327$ & $0.323$ \\
        \hhline{-|-|-|-|-}
        $\{\phi_c, \phi_p\}$          & $0.349$ & $0.337$ & $0.325$ & $0.318$ \\
        $\{\phi_c, \phi_g\}$          & $0.335$ & $0.326$ & $0.324$ & $0.320$ \\
        $\{\phi_p, \phi_g\}$          & $0.338$ & $0.330$ & $0.327$ & $0.322$ \\
        \hhline{-|-|-|-|-}
        HiMat & $\mathbf{0.329}$ & $\mathbf{0.313}$ & $\mathbf{0.303}$ & $\mathbf{0.295}$ \\
        \noalign{\hrule height 1.5pt}
    \end{tabular}
    \caption{
    Component ablation study for HiMat. Values are mean test MAEs across five folds.}
    \label{tab:ablation}
\end{table}

\begin{table}[!b]
    \centering
    \setlength{\tabcolsep}{3pt}
    \begin{tabular}{l|cccc}
        \noalign{\hrule height 1.5pt}
        \textbf{Fingerprint} & $\mathbf{MAE^{(1)}}$ & $\mathbf{MAE^{(2)}}$ & $\mathbf{MAE^{(3)}}$ & $\mathbf{MAE^{(4)}}$ \\
        \hhline{-|-|-|-|-}
        ACSF                       & $0.340$ & $0.324$ & $0.321$ & $0.318$ \\
        Coulomb                    & $0.349$ & $0.340$ & $0.329$ & $0.317$ \\
        Ewald                      & $0.351$ & $0.329$ & $0.319$ & $0.314$ \\
        Sine                       & $0.346$ & $0.336$ & $0.321$ & $0.318$ \\
        \hhline{-|-|-|-|-}
        SOAP & $\mathbf{0.329}$ & $\mathbf{0.313}$ & $\mathbf{0.303}$ & $\mathbf{0.295}$ \\
        \noalign{\hrule height 1.5pt}
    \end{tabular}
    \caption{
    Fingerprint ablation for $\phi_g$. Values are mean test MAEs across five folds.}
    \label{tab:fingerprint-ablation}
\end{table}

The increasing gap between HiMat and the best two-component configuration from round 1 to round 4 suggests that the composition, prototype, and geometry signals provide complementary information that becomes increasingly valuable as the labeled set expands.

We further investigate the robustness of the geometry component by replacing the SOAP~\citep{bartok2013representing} fingerprint used in $\phi_g$ with four alternative fingerprints: ACSF~\citep{behler2007generalized}, Coulomb~\citep{rupp2012fast}, Ewald~\citep{faber2015crystal}, and Sine~\citep{faber2015crystal}. \autoref{tab:fingerprint-ablation} compares these fingerprints with the SOAP fingerprint adopted by HiMat. SOAP achieves the lowest MAE at every round among all five fingerprints, indicating that the local structural information captured by SOAP provides a more effective geometric novelty signal.

\section{Conclusion}
In this work, we revisit informativeness estimation for materials discovery under distribution shift. We argue that effective discovery requires identifying materials that extend beyond the current knowledge boundary, and that such novelty is inherently hierarchical, arising jointly from composition, crystallographic prototype, and local geometric environments. We therefore propose HiMat, a framework that transforms hierarchical material novelty into a unified informativeness score for discovery. We further establish a multi-round evaluation protocol that accounts for distribution shift, enabling systematic comparison of discovery strategies beyond conventional random splits. Through realistic scenarios spanning the temporal evolution of materials databases and the exploration of high-temperature superconductors, we demonstrate that novelty-driven selection can more effectively expand the boundary of known materials. Future work may explore richer structural representations and incorporate additional scientific priors to further improve the efficiency and reliability of autonomous materials discovery.

\FloatBarrier
\bibliographystyle{aaai2027}
\bibliography{references}
\par\pagebreak

\end{document}